\documentclass[11pt]{article}
\usepackage[final]{acl}
\usepackage{times}
\usepackage{latexsym}
\usepackage[T1]{fontenc}
\usepackage[utf8]{inputenc}
\usepackage{microtype}
\usepackage{inconsolata}
\usepackage{graphicx}
\usepackage{svg}
\usepackage{amsmath}
\usepackage{booktabs}
\usepackage{pifont}
\newcommand{\cmark}{\ding{51}} 
\newcommand{\xmark}{\ding{55}} 
\usepackage{multirow}
\usepackage{makecell}
\usepackage[most]{tcolorbox}
\usepackage{amsmath,amssymb}
\usepackage[T1]{fontenc}
\newtcbox{\headerboxA}{on line,
  colback=orange!25, colframe=black!50!black,
  boxrule=0.4pt, arc=2pt,
  top=0pt, bottom=0pt, left=1pt, right=1pt}
\newtcbox{\headerboxB}{on line,
  colback=cyan!25, colframe=black!50!black,
  boxrule=0.4pt, arc=2pt,
  top=0pt, bottom=0pt, left=1pt, right=1pt}
\usepackage{xcolor}
\usepackage{subcaption}
\usepackage{cleveref}

\title{Vocabulary Adaptation for Modeling Cross-Lingual Transfer \\ in Second Language Models}
\author{
\textbf{Zhuojing Huang}\textsuperscript{$\diamondsuit$}
\quad
\textbf{Miyu Oba}\textsuperscript{$\clubsuit$}
\quad
\textbf{Lisa Beinborn}\textsuperscript{$\diamondsuit$}
\\[3pt]
\textsuperscript{$\diamondsuit$} University of Göttingen, Germany
\\
\textsuperscript{$\clubsuit$} Nara Institute of Science and Technology, Japan
\\[3pt]
\textsuperscript{$\diamondsuit$} \texttt{firstname.lastname@uni-goettingen.de}
\\
\textsuperscript{$\clubsuit$} \texttt{oba.miyu.ol2@naist.ac.jp}
}

\begin{document}
\maketitle
\begin{abstract}
A central phenomenon in second language acquisition is cross-lingual transfer: knowledge from a learner's first language (L1) influences their acquisition and online processing of a second language (L2). Transfer effects are particularly noticeable on the lexical level. However, current approaches to modeling second language acquisition typically treat vocabulary construction as a default design rather than a factor that actively shapes cross-lingual transfer. In this work, we compare different conditions for introducing L2 vocabulary into the existing L1 representation space. We evaluate their impact on both the morphosyntactic proficiency of L2 models and the extent to which model surprisal predicts eye-tracking measures from human L2 readers. While previous work commonly adopts a shared bilingual vocabulary before L1 training, we show that introducing the bilingual vocabulary after L1 acquisition is crucial for capturing cross-lingual transfer and provides a better account of variation in human L2 reading behavior.\footnote{Code available at \raisebox{-0.33em}{\includegraphics[height=1.2em]{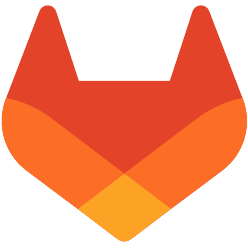}} 
  \href{https://gitlab.gwdg.de/huds/projects/l2-vocab-adaptation.git}{GitLab repository}}

\end{abstract}

\section{Introduction}
Learning a new language is not an isolated process. Linguistic knowledge from a learner's first language (L1) can both facilitate and constrain the learning process of the second language (L2). Cross-lingual transfer is particularly evident in vocabulary learning, as learners usually find words from the L2 easier to process if they recognize similar lexical forms from their L1 \citep{odlin-1989-language, ringbom-jarvis-2009-importance, beinborn-etal-2014-readability}. For example, the English word \emph{handbook} shares a similar surface form with the German word \emph{Handbuch}, allowing German learners to benefit from orthographic and morphological overlap when learning the word. In contrast, Spanish learners may find it more difficult to establish a connection between the novel lexical form and the Spanish word \emph{manual} \citep{skidmore-etal-2025-transformer, mayer-martins-etal-2026-boostedcats}. L1 influence has also been observed at the morphosyntactic level. The sensitivity of L2 learners to morphological information increases when similar morphemes exist in their L1, resulting in distinct acquisition orders \citep{murakamiL1InfluenceAcquisition2016} and processing differences for L2 morphemes. For instance, Spanish learners of English are more sensitive to subject--verb agreement violations, whereas Chinese learners often fail to detect such violations during online processing despite showing explicit knowledge of agreement rules in offline tests \citep{footeIntegratedKnowledgeAgreement2011, jiangMorphologicalInsensitivitySecond2004}. 

\begin{figure}[t]
    \centering
        \includegraphics[width=1 \linewidth]{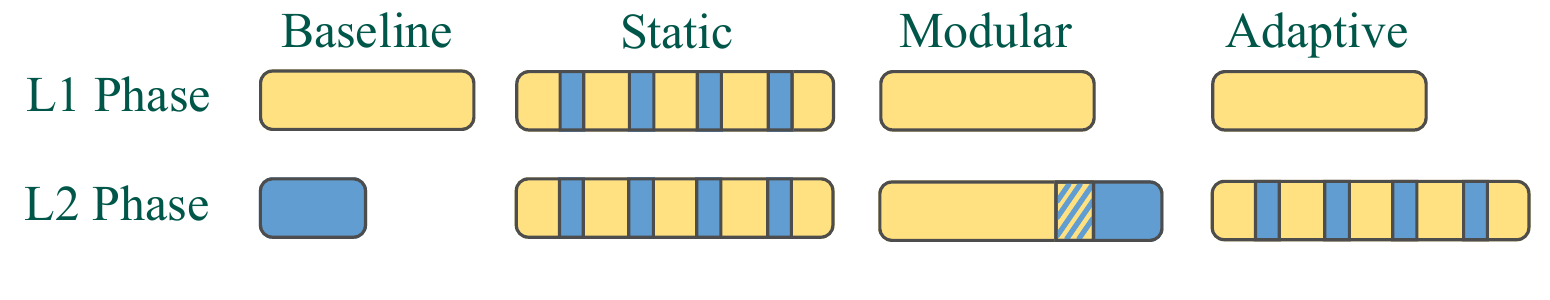}
    \caption{Conceptual overview of vocabulary conditions in this work. Yellow segments are L1 tokens; blue segments are L2 tokens. Each row shows the vocabulary used in the L1 phase (top) and the L2 phase (bottom).}
    \label{fig:figure1}
\end{figure}

Although studies on human L2 learners provide detailed empirical observations of cross-lingual transfer, isolating causal mechanisms remains challenging due to individual differences and limited experimental control. In computational models of language, we can directly manipulate mechanisms of cross-lingual transfer to better predict how transfer effects influence second language acquisition. \citep{yadavalli-etal-2023-slabert,constantinescu-etal-2025-investigating,salhan-etal-2026-beetle}. Previous work reported diverging findings regarding the strength of the transfer and its relation to the typological distance between the L1 and the L2 \citep{oba-etal-2023-second,aoyama-schneider-2024-modeling}. We identify one key difference in the experimental setup: the mechanism for introducing L2 vocabulary into the existing L1 representation space. Despite the central role of vocabulary learning for human second language acquisition, modeling the L2 vocabulary remains understudied and is often treated as a minor engineering detail. In this study, we address this gap by explicitly manipulating the vocabulary design to test its influence on cross-lingual transfer in L2 models. We compare four conditions for modeling the L2 vocabulary, schematically illustrated in \Cref{fig:figure1}. We implement two conditions used in previous work: for the \textsc{Baseline}, the L1 vocabulary is completely replaced by an L2-only vocabulary, and the \textsc{Static} approach uses a jointly trained bilingual vocabulary initialized already at the beginning of training (before the L1 phase). We contrast these existing approaches with two novel conditions that both integrate the L2 vocabulary after the L1 phase: \textsc{Modular} merges a separately trained L2 vocabulary into the existing L1 embeddings, and \textsc{Adaptive} initializes a jointly trained bilingual vocabulary after the L1 phase. 

We evaluate cross-lingual transfer across different vocabulary conditions along two axes. First, we assess the morphosyntactic proficiency of the L2 models to determine whether their learning trajectories show typologically conditioned patterns similar to those observed in human L2 learners. Second, we test whether the online processing patterns of the model align with human reading times by extracting surprisal profiles. Our results indicate that choices for the vocabulary design strongly affect how L1 knowledge is preserved during L2 learning. Introducing bilingual lexical representations only after L1 pretraining consistently yields the strongest grammatical performance and leads to better alignment with human processing patterns.

\section{Cross-Lingual Transfer in L2 Learning}
Cross-lingual transfer plays a critical role in second language acquisition. We review the main findings and discuss how the underlying transfer mechanisms can be tested in computational models. 

\subsection{Cross-lingual Transfer in Humans}
Research in second language acquisition provides ample evidence that a learner’s L1 shapes their learning process of an L2 \citep{odlin-1989-language, ellis-2006-selective, jarvis-pavlenko-2008-crosslinguistic}. L2 readers generally tend to fall back on lexical shortcuts and underuse syntactic principles \citep{marinisGapsSecondLanguage2005,clahsenContinuityShallowStructures2006}. This preference for shallow local structures increases the importance of transfer effects caused by lexical facilitation. Words that share similar form and meaning across languages allow learners to map L2 words onto familiar L1 representations and reduce the learning and processing effort \citep{beinborn-etal-2014-readability, mayer-martins-etal-2026-boostedcats}. Multiple studies show that cognates are consistently processed faster than non-cognates, even in highly constraining contexts \citep{vanhellForeignLanguageKnowledge2002, duyck-etal-2007-visual, vanassche-etal-2011-influence, LAURO2017217}. Another form of local cross-lingual transfer occurs at the morphological level. It has been shown that the L1 influences the acquisition order of grammatical morphemes \citep{murakamiL1InfluenceAcquisition2016, luk-shirai-2009-acquisition}. A grammatical morpheme such as the third-person singular \emph{-s} in English is acquired earlier when an equivalent category is present in the L1. These initial differences can persist in more advanced L2 learning stages and influence online sentence processing \citep{murakamiL1InfluenceAcquisition2016}. It is generally assumed that greater typological proximity of the L1 and L2 leads to stronger transfer effects \citep{ringbom-2007-crosslinguistic}. However, most studies with human L2 learners are limited to a small set of language pairs, limiting the generalizability of this assumption. When examining transfer in computational models, we can more easily vary the language pairs, while keeping other parameters constant.  

\subsection{Cross-lingual Transfer in Models}
\label{sec:l2lm-work}
The cognate facilitation effect observed for human L2 learning suggests that lexical overlap is an important driver of cross-lingual transfer. In computational models, vocabulary sharing can yield higher performance in few-shot transfer across languages \citep{pires-etal-2019-multilingual,wu-dredze-2019-beto} when accounting for cross-lingual similarities \citep{patil-etal-2022-overlap, liang-etal-2023-xlm}. Beyond these experiments with massively multilingual models optimized for engineering efficiency of processing more than a hundred languages in parallel, studies with bilingual models that zoom in on local effects and simulate cognitively plausible accounts of cross-lingual transfer remain scarce and provide contradictory findings regarding the observation of L1 transfer effects and the influence of the typological proximity of the L1--L2 pair.

Most bilingual models that aim to model second language acquisition are trained in two sequential phases. During the L1 phase, the model is exclusively trained on L1 text. In the following L2 phase, the model is additionally trained on L2 texts, which are usually presented in an interleaving fashion with varying L1--L2 ratios \citep{salhan-etal-2026-beetle}. We identify three conditions for adjusting the vocabulary to the L2 stage. 

\paragraph{Separate vocabularies.} In several approaches, the L1 vocabulary is completely replaced with an L2 vocabulary following a transfer approach proposed by \citet{artetxe-etal-2020-cross} and \citet{papadimitriou-jurafsky-2020-learning}. With this setup, \citet{papadimitriou-jurafsky-2020-learning} and \citet{yadavalli-etal-2023-slabert} show that the L1 can influence L2 performance and that transfer strength is sensitive to the typological distance between the L1 and the L2. In contrast, \citet{aoyama-schneider-2024-modeling} evaluate both morphosyntactic proficiency and online processing profiles for the L2 and find limited evidence for consistent L1-specific effects. We use this strategy as our \textsc{Baseline}.

\paragraph{Shared vocabulary.} Approaches targeting lexical transfer use a shared bilingual vocabulary from the start (i.e., at the onset of the L1 phase) to explicitly preserve lexical overlap between languages. We refer to this strategy as \textsc{Static}. \citet{constantinescu-etal-2025-investigating} show that this approach increases L1 transfer effects during L2 learning, and that the strength of the transfer can be altered by varying model plasticity. Two recent studies on lexical transfer effects of cognates show that constraining the degree of vocabulary overlap measurably affects transfer effects observed in downstream performance and alignment to human reading times \citep{kallini-etal-2025-false, krjanec-etal-2026-is}. They vary the extent to which shared surface forms are mapped by accounting for their semantic similarity (i.e., inhibiting the mapping of false friends). 

\paragraph{Merged vocabulary.}
 \citet{oba-etal-2023-second} merge L2 tokens into the existing L1 vocabulary at the onset of the L2 phase. They find that L1 pretraining can facilitate L2 generalization, but do not identify a clear pattern for the influence of typological proximity between the L1 and the L2. We refer to this strategy as \textsc{Modular}. In pilot studies, we observed that this strategy is sensitive to the prioritization of the merge rules of the tokenizer during the L2 phase. While \citet{oba-etal-2023-second} prioritize L1 tokenization (effectively applying L1 merges before L2-specific merges), we prioritize L2 tokenization to increase the benefit of vocabulary overlap. 

We assume that the contradictory findings in previous studies can be consolidated by explicitly contrasting vocabulary conditions while keeping other modeling parameters fixed. We additionally introduce the \textsc{Adaptive} strategy that switches from an L1-only vocabulary in the first phase to a shared vocabulary in the second phase.

\section{Experimental Setup}
We model English L2 learning with a decoder-only language model. We compare two modeling architectures, seven L1s, two adaptation regimes for the L2 stage (lexical swap vs. full adaptation), and four conditions for modeling the vocabulary. Results for each experimental configuration are averaged across three random seeds. 

\subsection{Training Setup}
Our experimental pipeline follows a two-stage sequential learning setup across seven L1s (German, Dutch, Spanish, Portuguese, Arabic, Chinese, and Japanese), with English serving as the common L2.\footnote{We use ISO 639-1 two-letter language codes in this paper.} We follow the modeling setup in \citet{aoyama-schneider-2024-modeling} and train a GPT-2-small model on the first 200 million tokens of the corresponding CC100 language corpus \citep{conneau-etal-2020-unsupervised} until reaching a total training budget of 4 billion L1 tokens. For comparison, we additionally train a Pico-medium model that uses the RoPE approach for position-sensitive attention \citep{diehl-martinez-etal-2025-pico, SU2024127063}.\footnote{We report training hyperparameters in \Cref{app:hyperpara}.} The choices of model size and token budget are motivated by previous work on small-scale language models and their ability to capture human-like learning and processing patterns \citep{oh-schuler-2023-transformer, oh-schuler-2023-surprisal, oh-etal-2024-frequency, de-varda-marelli-2023-scaling}.

\subsection{L2 Adaptation Regime}
For the L2 stage, we conduct continual pre-training to adapt the L1 models to English and compare two adaptation regimes. We save model checkpoints every 10 million English tokens up to 100 million tokens to analyze the early training dynamics and compare them to later checkpoints at 500 million, 1 billion, and 2 billion tokens. As an additional control, we train a purely monolingual model on 2 billion English tokens. 

\paragraph{Full adaptation with L1 replay.}
We train the model on bilingual data during the L2 stage by interleaving L1 and L2 sentences at a 1:1 ratio and update all model parameters. 

\paragraph{Lexical swap.}
This variant was used in earlier work to adapt a model to an L2 by retraining only the lexical components \citep{artetxe-etal-2020-cross,papadimitriou-jurafsky-2020-learning}. Only the initial embedding and the final language modeling head are updated; the remaining transformer blocks remain frozen. The model is trained exclusively on L2 data at this stage. In order to reproduce the setup with frozen transformer blocks, we only apply the lexical swap to our GPT-2 model with absolute positional embeddings and not to our Pico model that encodes position in the attention matrices. 

\subsection{Vocabulary Design}
\label{sec:vocab_design}
We train all tokenizers using \texttt{SentencePieceBPE} \citep{tokenizers} from the Hugging Face library on the respective CC100 dataset for each language \citep{conneau-etal-2020-unsupervised}. We scale the training data size proportionally to the tokenizer vocabulary size, using 2.5, 5.0, and 7.5 million sentences to train tokenizers with vocabulary sizes of 10k, 20k, and 30k, respectively.

\paragraph{\textsc{Baseline}.}
Each L1 model is pretrained with an L1-specific tokenizer $T_{\mathrm{L1}}$ using a vocabulary $\mathcal{V}_{\mathrm{L1}}$ of 20,000 tokens. For the L2 training phase, the tokenizer is replaced by an English-only tokenizer $T_{\mathrm{L2}}$ with a smaller vocabulary $\mathcal{V}_{\mathrm{L2}}$ of 10,000 tokens to simulate lower proficiency. The input embedding layer and language modeling head are completely reinitialized, removing lexical representations acquired during L1 training.  \textsc{Baseline} cannot be combined with full adaptation, because $T_{\mathrm{L2}}$ segments L1 text into units that do not match those the transformer blocks learned during L1 pretraining, and the reinitialized embeddings discard the lexical knowledge needed to replay L1.

\paragraph{\textsc{Static}.}
In this condition, we use a bilingual tokenizer $T_{\mathrm{bilingual}}$ throughout both phases. It is trained on a 2:1 mix of L1 and L2 data, resulting in a shared vocabulary $V_{\mathrm{bilingual}}$ of 30,000 lexical entries. All entries therefore receive weight updates already during the L1 stage before L2 exposure. 

\paragraph{\textsc{Modular}.}
During the L1 training phase, the data is tokenized with $T_{\mathrm{L1}}$ using $\mathcal{V}_{\mathrm{L1}}$. During the L2 training phase, English text is tokenized using $T_{\mathrm{L2}}$ using $\mathcal{V}_{\mathrm{L2}}$. The difference from the \textsc{Baseline} condition lies in the embedding initialization. Instead of completely reinitializing the embedding layer, shared tokens in $\mathcal{V}_{\mathrm{L2}} \cap \mathcal{V}_{\mathrm{L1}}$ keep their pretrained embeddings. New L2-specific tokens in $\mathcal{V}_{\mathrm{L2}} \setminus \mathcal{V}_{\mathrm{L1}}$ are initialized to the mean embedding of the $\mathcal{V}_{\mathrm{L1}}$ embeddings. Due to varying ratios of lexical overlap across languages, the size of the vocabulary varies. See details in \Cref{app:vocab_stat}.

\paragraph{\textsc{Adaptive}.}
This condition uses $T_{\mathrm{L1}}$ in the L1 phase, just like the \textsc{Baseline} and the \textsc{Modular} condition. For the L2 phase, we use $T_{\mathrm{bilingual}}$ trained on both languages in parallel as in the \textsc{Static} condition. L1 tokens ($\mathcal{V}_{\mathrm{L1}} \cap V_{\mathrm{bilingual}}$) keep their pretrained embeddings. New L2-specific tokens ($\mathcal{V}_{\mathrm{bilingual}} \setminus \mathcal{V}_{\mathrm{L1}}$) are initialized to the mean embedding of the $\mathcal{V}_{\mathrm{L1}}$ embeddings. This condition enables L1--L2 vocabulary sharing while retaining previously learned lexical structure from the L1.

\section{Grammatical Proficiency of L2 Models}
In this section, we evaluate whether different vocabulary conditions lead to variation in the grammatical proficiency of the L2 and examine whether we observe L1-dependent transfer patterns. All figures report results for the Pico architecture; results for GPT-2 models are generally comparable and can be found in \cref{app:add_results}. 
\begin{figure}[h]
    \centering
    \includegraphics[width=0.9 \linewidth]{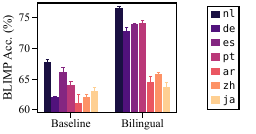}
    \caption{Accuracy for English morphological BLiMP tasks for L2 models with different L1s. We use our GPT-2 checkpoint after processing 90M English tokens for lexical swap adaptation. We compare the results of the \textsc{Baseline} using an L2-only vocabulary (averaged over three seeds) to the average of all other vocabulary conditions that facilitate vocabulary sharing (\textsc{Static}, \textsc{Modular}, \textsc{Adaptive}). Bars indicate the mean$\pm$SEM.}
    \label{fig:blimp-base-bi}
\end{figure}
\subsection{Method}
We evaluate grammatical knowledge using BLiMP \citep{warstadt-etal-2020-blimp-benchmark}, a benchmark consisting of minimal sentence pairs that differ only in a targeted grammatical phenomenon. Model predictions for a pair are evaluated as correct if the model assigns higher probability to the grammatical sentence than to the ungrammatical counterpart. Since vocabulary design primarily affects the representation and transfer of lexical knowledge and local dependencies, we focus on the 18 BLiMP tasks targeting morphological phenomena. For comparison, results averaged over all 67 BLiMP tasks can be found in \Cref{app:add_results}.

\subsection{Results and Discussion}
We carefully examine all of the morphological tasks and observe a clear difference between the L2-only baseline and the three conditions that facilitate vocabulary sharing. The performance difference between models with different L1s is much more pronounced in the models with shared vocabularies and better reflects the typological proximity of the language pair.

\label{sec:blimp_results}
\paragraph{Vocabulary sharing facilitates L1-dependent transfer patterns.}
We visualize the phenomenon in \Cref{fig:blimp-base-bi} using a 90M-checkpoint of a GPT-2 model trained with lexical swap adaptation. Previous work has shown that L1 knowledge can influence L2 learning in language models even when they only use reinitialized L2 embeddings, with stronger transfer effects often observed between linguistically related languages \citep{papadimitriou-jurafsky-2020-learning, yadavalli-etal-2023-slabert}. We find that these effects are highly dependent on how lexical representations are constructed. When using a model that accounts for vocabulary overlap, accuracy is consistently higher for the L1s sharing the Latin script. For the L2-only baseline, performance differences are generally smaller and do not consistently reflect linguistic distance. Our results indicate that preserving lexical overlap is important for modeling cross-lingual transfer effects in L2 learning. After establishing this general advantage for using shared vocabularies, we now zoom in on the different conditions.

\begin{figure*}[h]
    \centering
    \includegraphics[width=1 \linewidth]{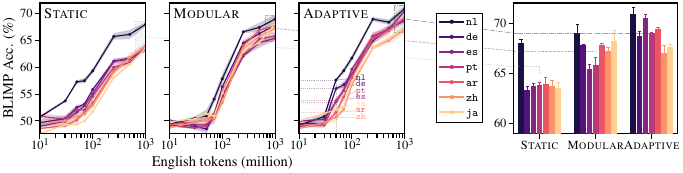}
    \caption{Morphological accuracy on English BLiMP tasks for an L2 model trained on the full adaptation regime that includes L1 replay. \textbf{Left:} mean $\pm$ SEM learning trajectories over English tokens for the three conditions \textsc{Static}, \textsc{Modular}, and \textsc{Adaptive}. Curves are seed-averaged, and shading indicates SEM. \textbf{Right:} Results for the checkpoint that has seen 1B English tokens.}
    \label{fig:blimp-trajectory}
\end{figure*}

\paragraph{Adaptive vocabulary best preserves L1-specific learning trajectories.}
We observe substantial differences in how L1-specific variation emerges during learning for the different vocabulary conditions in \Cref{fig:blimp-trajectory}. The models using the \textsc{Static} and \textsc{Modular} vocabularies yield relatively homogeneous learning trajectories and comparable final performance across languages. Our results are consistent with the findings by \citet{constantinescu-etal-2025-investigating} who note that L2 performance is not clearly correlated with L1--L2 proximity unless model plasticity is manipulated. In contrast, the \textsc{Adaptive} vocabulary produces the clearest separation between L1 backgrounds from the early stages of L2 learning: languages typologically closer to English, such as Dutch and German, diverge earlier from more distant languages. These language-specific developmental patterns closely resemble differences in the order of morphological acquisition observed in human L2 learners. \citet{murakamiL1InfluenceAcquisition2016} find that English L2 learners whose L1s are German, French, or Spanish acquire third-person singular \emph{-s}, plural \emph{-s}, and determiners earlier than learners whose L1s are Japanese or Korean.

\section{Processing Profiles of the L2 Models}
For a better understanding of local processing effects beyond sentence-level probability, we examine the surprisal profile of the L2 models and analyze parallels with human L2 reading behavior.

\subsection{Data}
We use stimuli from two datasets containing eye-tracking signals of English-as-L2 reading tasks for both the analysis of surprisal profiles and their alignment with human reading times. MECO contains data for 12 passages of natural English reading materials read by learners from a large range of L1s  \citep{kuperman-etal-2023-text,kuperman-etal-2025-new}. Unfortunately, it lacks data for Arabic and Japanese readers. We therefore complement it with the CELER dataset \citep{berzak-etal-2022-celer}, which provides reading data for short sentences selected from news articles from L2 readers across five L1s (lacking data for German and Dutch). As CELER was specifically designed to include L2 learners with varying proficiency levels, we expect larger individual variability and focus more on MECO in our analyses to isolate cross-lingual differences. We provide additional details about the datasets in \Cref{app:et_statistics}. 

As we are particularly interested in lexical transfer, we examine cognate facilitation effects observed in human L2 readers. We obtain the English--Dutch cognate list from \citet{lefever-etal-2020-identifying}. For German and Spanish, we derive English--German and English--Spanish cognates from the curated resources of \citet{skidmore-etal-2025-transformer} by filtering translation pairs based on orthographic similarity using normalized Levenshtein distance. Details of the preprocessing procedure are provided in \Cref{app:cognate-preprocessing}. The lists serve as a look-up table for determining cognate status of the words in the eye-tracking stimuli as a binary variable. Words that occur in the list have a cognate status of 1; all other words are by default labeled as non-cognates. As the lists are not exhaustive, the cognate status variable is only a rough proxy, potentially underestimating cognateness for unknown words. We report the number of cognates involved in our analysis in \Cref{app:cognate-stats}. 

\subsection{Analysis of Model Surprisals}
We analyze the surprisal values predicted by our L2 models for the same English texts and compare surprisal profiles across pairs of L1s. We calculate the surprisal of a subword token $w_i$ given its preceding context ($w_{<i}$) as
\[
S(w_i) = -\log P(w_i \mid w_{<i}).
\]
Since surprisal is additive across constituent units \citep{wilcox-etal-2023-testing}, we sum the surprisals of consecutive subword tokens to obtain word-level surprisal values matching the eye-tracking stimuli. For each model, we construct a surprisal profile by assigning a surprisal value to each word of the passage in its original order. To compare the processing profiles of two models with different L1 backgrounds, we align their word-level surprisal vectors within each text unit (a passage for MECO and a sentence for CELER) and compute the Pearson correlation coefficient after removing lexical confounds like frequency, word length, and word position in the text. This measure quantifies whether two models assign similar relative surprisal to individual words, capturing the extent to which they predict comparable patterns of processing difficulty. We average the correlation coefficients across text units to obtain a single similarity score for each pair of L1-specific models. Higher correlations indicate greater agreement in predicting the relative processing difficulty of L2 words.

\begin{figure*}[h]
    \centering
    \includegraphics[width=1 \linewidth]{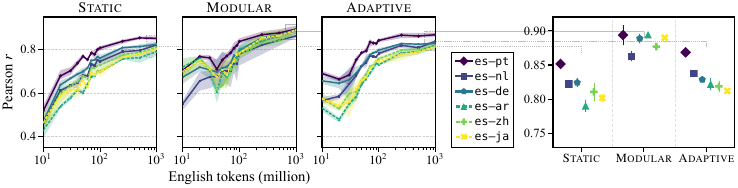}
    \caption{Similarity of L2 surprisal profiles expressed as Pearson's correlation over word-level surprisal for pairs of L1s. For readability, we only plot all possible pairs involving Spanish, but tendencies for other language pairs are comparable. We examine trajectories over L2 learning data (left) and zoom in on the final checkpoint with 1B English exposure (right).}
    \label{fig:surprisal}
\end{figure*}

\subsection{Alignment with Reading Time}
\label{sec:cognate_method}
We compare the surprisal profiles of the models to word fixation times collected in eye-tracking experiments with L2 readers. In line with earlier psycholinguistic analyses linking human reading behavior and language model predictions \citep{levyExpectationBasedSyntacticComprehension2008, smithEffectWordPredictability2013, hollenstein-beinborn-2021-relative, de-varda-marelli-2022-effects, aoyama-schneider-2024-modeling,krjanec-etal-2026-is}, we fit a linear model predicting log-transformed reading time $\log (\mathrm{RT}_i$) for each word $w_i$. We use three standard lexical predictors for each word, namely, word length ($\ell_i$), frequency ($\log(f_i)$), and within-text word position ($p_i$) for our baseline. We then compare how predictions improve when adding word-level surprisal $s(w_i)$ from our L2 models as an additional variable:

\begin{equation}
\begin{aligned}
\log(\mathrm{RT}_i)
    &= \beta_0
     + \beta_1\,\ell_i 
     + \beta_2\,\log(f_i)
     + \beta_3\,p_i \\
    &\quad + \beta_4\,s(w_i)
     + \varepsilon_i.
\end{aligned}
\label{eq:reading_time_model}
\end{equation}
We quantify model fit on held-out participants. For each L1 group, we split the participants into five folds, fit the baseline and the full model with ordinary least squares on the training participants, and predict the log dwell times of the held-out participants. For each participant with at least 30 held-out words, we compute the coefficient of determination between the predicted and the observed log dwell times:

\begin{equation}
R^2
=
1-
\frac{\sum_i(\mathrm{RT}_i-\widehat{\mathrm{RT}}_i)^2}
{\sum_i(\mathrm{RT}_i-\overline{\mathrm{RT}})^2},
\end{equation}
and report the additional explanatory power of surprisal $\Delta R^2$. 
\begin{equation}
\Delta R^2 = R^2_{\mathrm{surprisal}} - R^2_{\mathrm{base}}.
\end{equation}

Since every participant receives a $\Delta R^2$ score for each model, we compare models with paired two-sided Wilcoxon signed-rank tests on the participant-level differences \citep{Rey2011}, apply Holm-Bonferroni correction within each family of contrasts \citep{Holm1979}, and report median differences with 95\% bootstrap confidence intervals. We test \textbf{(i)} differences between the vocabulary conditions and \textbf{(ii)} L2 models against a monolingual English baseline. 

\paragraph{Analyzing cognates.} The cognate facilitation effect refers to the processing advantage that L2 readers experience for words with overlapping lexical representations in their L1 \citep{LAURO2017217, Tiffin-Richards_2024}. We test whether surprisal from the L2 models tracks human reading times on cognates, i.e., whether the models capture lexical processing differences associated with cross-lingual overlap.  We focus on MECO readers with the L1s German, Dutch, and Spanish, for which cognate lexicons are available. Cognates are relatively rare in the texts (46 to 132 word types and 5--16\% of the observations per L1). To test whether improvements in reading time prediction can be attributed to cognates, we fit separate prediction models for cognates and non-cognates. We keep the rest of the cross-validation setup consistent and calculate $\Delta R^2$ for held-out participants relative to the baseline. Cognate gain is then reported as the difference between the median $\Delta R^2$ on cognates and on non-cognates. A positive value means that surprisal is more helpful for predicting reading times on cognates than on other words.

\subsection{Results and Discussion}
\label{sec:rt_fit}
The results address two questions: 1) Do L2 models trained with different vocabulary conditions produce surprisal profiles that reflect the typological relationships between their L1s? 2) Does surprisal from these L2 models explain human L2 reading times beyond lexical predictors and a monolingual English baseline?

\paragraph{Vocabulary design shapes typological structure in processing profiles.}
Our results generally confirm the assumption that similarity in surprisal profiles correlates with L1--L2 proximity. We illustrate the phenomenon for all language pairs involving Spanish in \Cref{fig:surprisal}. We see that Pearson's correlation of surprisal profiles gradually increases with growing L2 exposure. Correlation is highest between the related languages Spanish and Portuguese for all conditions. When examining the differences between the vocabulary conditions, we see that models trained with the \textsc{Adaptive} or \textsc{Static} vocabulary exhibit stronger differences in surprisal profiles across languages and that similarities are ordered by typological proximity of the language pair. The typological patterns are strongest for the \textsc{Adaptive} condition, whereas models trained with the \textsc{Modular} condition show no clear pattern of typological sensitivity. The analysis of the surprisal profiles supports the findings from the grammatical evaluation and strengthens our conclusion that modeling decisions for the vocabulary heavily influence to what extent transfer effects surface in L2 models. 

\begin{figure}[t]
    \centering
    \includegraphics[width=0.92 \linewidth]{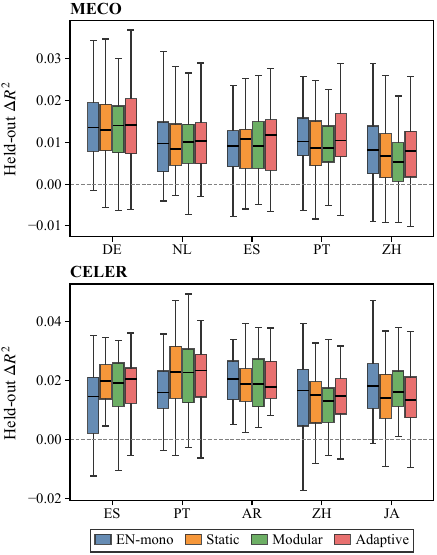}
    \caption{Per-participant incremental $R^2$ ($\Delta R^2$) obtained by adding surprisal to a linear model predicting log reading times from log word frequency, word length, and word position. Surprisal is extracted from the English-only baseline (\textsc{EN-mono}) and the three bilingual vocabulary conditions (\textsc{Static}, \textsc{Modular}, and \textsc{Adaptive}) after they have seen $\sim$ 1 billion English words. Top: MECO. Bottom: CELER. Boxes show the distribution of participant-level $\Delta R^2$; the dashed line indicates no improvement over the baseline.}
    \label{fig:delta_r2}
\end{figure}

\begin{figure}[t]
    \centering
    \includegraphics[width=0.92 \linewidth]{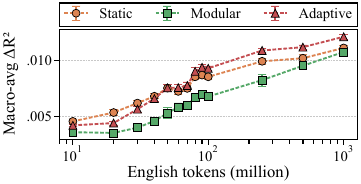}
    \caption{Macro-average incremental surprisal fit (mean per-participant $\Delta R^2$, averaged over five MECO L1 groups) as a function of English tokens seen during the L2 stage. Points show mean ± SEM across three training seeds.}
    \label{fig:delta_r2_checkpoints}
\end{figure}

\paragraph{Surprisal from L2 language models predicts human L2 reading behavior.}
\Cref{fig:delta_r2} shows that adding surprisal information as a variable to a linear model for reading time prediction leads to better predictions across all L2 models compared to a model using only lexical predictors. The L2 models are on average more predictive than a monolingual English baseline, especially the ones trained with \textsc{Adaptive} vocabulary. We see this pattern across all L1s in MECO and some L1s in CELER. This indicates that L1-informed models capture aspects of processing difficulty relevant to human L2 comprehension. As in all eye-tracking datasets, individual variation is high and not all participants can be predicted equally well \citep{brandl-hollenstein-2022-every}. 

We analyze how the fit to MECO reading times progresses with increasing L2 data and track incremental surprisal fit ($\Delta R^2$) in \Cref{fig:delta_r2_checkpoints} across all languages (see \Cref{fig:delta_r2_checkpoints_l1} in \Cref{app:add_results} for per-L1 results). We see an early advantage of the \textsc{Static} vocabulary that can directly transfer the embedding representations of the L1 phase, but with increasing amounts of L2 data, surprisal extracted from the model using the \textsc{Adaptive} vocabulary is more beneficial for predicting reading times.

These results extend previous findings showing that multilingual models can predict human reading behavior across L1 and L2 settings. For example, \citet{de-varda-marelli-2022-effects} find that mBERT surprisal aligns with eye-tracking data, but its effects are weaker for L2 than L1 readers. Unlike mBERT, which is trained on all languages jointly, our training setup allows us to examine how prior linguistic knowledge shapes later language learning.

\paragraph{Inconsistent benefits for modeling cognates.}
We find a stronger reading time prediction for cognates than for non-cognates only for the Spanish L2 model relative to the monolingual baseline. For German and Dutch, the differences are not significant. We assume that our cognate-lookup process is inherently noisy, and given the small number of cognates in the eye-tracking stimuli, our analysis does not yet warrant systematic conclusions. In future work, we plan to examine the cognate facilitation effect under more controlled conditions in line with \citet{krjanec-etal-2026-is}.

\section{Conclusion}
Cross-lingual transfer is a defining characteristic of human second language acquisition, yet it remains unclear how such transfer should be modeled and to what extent models can predict transfer in human learners. In this work, we show that often overlooked design decisions for modeling the L2 vocabulary play a central role in determining how previously acquired L1 knowledge is reused during L2 learning.

We find that vocabulary choices substantially affect the observability of L1-dependent differences in grammatical proficiency. Models trained with an L2-only vocabulary obscure L1-specific effects, whereas bilingual vocabularies preserve and amplify typologically meaningful transfer patterns. Among the conditions we considered, the \textsc{Adaptive} vocabulary, which introduces bilingual representations only after monolingual L1 pretraining, consistently produced the highest grammatical performance and its learning trajectories resemble more closely those reported in psycholinguistic studies of second language acquisition.

The surprisal and eye-tracking analyses support our findings. Most bilingual L2 models predict human reading times better than an English-only baseline, and surprisal values extracted from models with an \textsc{Adaptive} vocabulary generally yield the strongest alignment with human reading behavior. Our cognate analysis remains inconclusive due to the small number of cognates in the eye-tracking stimuli.  

Our results suggest that vocabulary design should not be regarded as a default engineering decision when modeling L2 learning. The common practice of learning a joint vocabulary before any L1 training implicitly assumes shared lexical representations from the outset, an assumption that is difficult to reconcile with human language learning. Instead, adapting the vocabulary after L1 acquisition leads to models that are more cognitively plausible across linguistic benchmarks and online processing evaluation.

\section*{Author Contributions}
\textbf{Z.H.:} Conceptualization, Literature review, Analysis, Visualization, Writing---original draft, Writing---review \& editing.
\textbf{M.O.:} Conceptualization, Literature review, Dataset preprocessing, Writing---original draft, Writing---review \& editing. 
\textbf{L.B.:} Supervision, Conceptualization, Literature review, Analysis, Writing---review \& editing.

\section*{Acknowledgments}
We thank the reviewers for the thoughtful and detailed feedback. This research was partially supported by the zukunft.niedersachsen program of the VolkswagenStiftung (L.B., Z.H.), the NWO grant Vl.Veni.211C.039 (L.B.), and the JSPS KAKENHI grant 25KJ1824 (M.O.).

\section*{Limitations}

While our results show that vocabulary design plays an important role in shaping cross-lingual transfer in modeling L2, several limitations remain. First, our vocabulary conditions introduce bilingual lexical representations at a fixed point before L2 learning and keep the vocabulary unchanged throughout subsequent training. This differs from human learning, as lexical knowledge expands over time, requiring continuous reorganization of the representations as new words are encountered. The effects observed in this work should be interpreted as mechanisms that influence cross-lingual transfer in language models rather than as a complete model of human L2 acquisition. Future work could explore more dynamic vocabulary growth mechanisms that better reflect the evolving nature of lexical learning. Additionally, our experiments focus on English as a common L2 and a limited set of L1 backgrounds. While this design enables controlled comparisons across vocabulary conditions, transfer effects may differ for other language combinations, particularly those involving different writing systems, degrees of lexical overlap, or morphological properties. Extending this analysis to a broader range of L1--L2 pairs will be important for understanding the generality of vocabulary-driven transfer effects.

\section*{Ethical Considerations}
This work uses previously collected eye-tracking datasets (MECO and CELER) which provide reading behavior data from English L2 speakers. Both datasets were collected in accordance with established ethical guidelines, including informed consent from all participants. All data used in this study are fully anonymized. No personally identifiable information of the participants is accessible, and the datasets are distributed for research purposes under conditions that protect participant privacy. The study does not involve any new data collection or interaction with human subjects. The research focuses on modeling aggregate patterns of second language processing, and neither seeks to draw conclusions about individual learners nor enables the profiling of specific individuals.

We acknowledge that modeling differences across language backgrounds may raise concerns about stereotyping or misuse. In this work, L1-related variation is studied strictly as a linguistic and cognitive phenomenon to better understand second language acquisition and processing. The findings are intended to support more inclusive and representative language technologies rather than to evaluate or rank speakers of different linguistic backgrounds.

Overall, this research adheres to ethical standards for the use of human behavioral data and aims to contribute responsibly to the study of multilingual language processing.

\bibliography{anthology-1,anthology-2,custom}

\begin{thebibliography}{54}
\providecommand{\natexlab}[1]{#1}

\bibitem[{Aoyama and Schneider(2024)}]{aoyama-schneider-2024-modeling}
Tatsuya Aoyama and Nathan Schneider. 2024.
\newblock \href {https://doi.org/10.18653/v1/2024.emnlp-main.283} {Modeling
  nonnative sentence processing with {L}2 language models}.
\newblock In \emph{Proceedings of the 2024 Conference on Empirical Methods in
  Natural Language Processing}, pages 4927--4940, Miami, Florida, USA.
  Association for Computational Linguistics.

\bibitem[{Artetxe et~al.(2020)Artetxe, Ruder, and
  Yogatama}]{artetxe-etal-2020-cross}
Mikel Artetxe, Sebastian Ruder, and Dani Yogatama. 2020.
\newblock \href {https://doi.org/10.18653/v1/2020.acl-main.421} {On the
  cross-lingual transferability of monolingual representations}.
\newblock In \emph{Proceedings of the 58th Annual Meeting of the {A}ssociation
  for {C}omputational {L}inguistics}, pages 4623--4637, Online. Association for
  Computational Linguistics.

\bibitem[{Beinborn et~al.(2014)Beinborn, Zesch, and
  Gurevych}]{beinborn-etal-2014-readability}
Lisa Beinborn, Torsten Zesch, and Iryna Gurevych. 2014.
\newblock \href {https://doi.org/10.1075/itl.165.2.02bei} {Readability for
  foreign language learning: {{The}} importance of cognates}.
\newblock \emph{ITL - International Journal of Applied Linguistics},
  165(2):136--162.

\bibitem[{Berzak et~al.(2022)Berzak, Nakamura, Smith, Weng, Katz, Flynn, and
  Levy}]{berzak-etal-2022-celer}
Yevgeni Berzak, Chie Nakamura, Amelia Smith, Emily Weng, Boris Katz, Suzanne
  Flynn, and Roger Levy. 2022.
\newblock \href {https://doi.org/10.1162/opmi_a_00054} {{{CELER}}: {{A}}
  365-participant corpus of eye movements in {{L1}} and {{L2 English}}
  reading}.
\newblock \emph{Open Mind: Discoveries in Cognitive Science}, 6:41--50.

\bibitem[{Brandl and Hollenstein(2022)}]{brandl-hollenstein-2022-every}
Stephanie Brandl and Nora Hollenstein. 2022.
\newblock \href {https://doi.org/10.18653/v1/2022.aacl-short.10} {Every word
  counts: A multilingual analysis of individual human alignment with model
  attention}.
\newblock In \emph{Proceedings of the 2nd Conference of the {A}sia-Pacific
  Chapter of the {A}ssociation for {C}omputational {L}inguistics and the 12th
  International Joint Conference on Natural Language Processing (Volume 2:
  Short Papers)}, pages 72--77, Online only. Association for Computational
  Linguistics.

\bibitem[{Clahsen and Felser(2006)}]{clahsenContinuityShallowStructures2006}
Harald Clahsen and Claudia Felser. 2006.
\newblock \href {https://doi.org/10.1017/S0142716406060206} {Continuity and
  shallow structures in language processing}.
\newblock \emph{Applied Psycholinguistics}, 27(1):107--126.

\bibitem[{Conneau et~al.(2020)Conneau, Khandelwal, Goyal, Chaudhary, Wenzek,
  Guzm{\'a}n, Grave, Ott, Zettlemoyer, and
  Stoyanov}]{conneau-etal-2020-unsupervised}
Alexis Conneau, Kartikay Khandelwal, Naman Goyal, Vishrav Chaudhary, Guillaume
  Wenzek, Francisco Guzm{\'a}n, Edouard Grave, Myle Ott, Luke Zettlemoyer, and
  Veselin Stoyanov. 2020.
\newblock \href {https://doi.org/10.18653/v1/2020.acl-main.747} {Unsupervised
  cross-lingual representation learning at scale}.
\newblock In \emph{Proceedings of the 58th Annual Meeting of the {A}ssociation
  for {C}omputational {L}inguistics}, pages 8440--8451, Online. Association for
  Computational Linguistics.

\bibitem[{Constantinescu et~al.(2025)Constantinescu, Pimentel, Cotterell, and
  Warstadt}]{constantinescu-etal-2025-investigating}
Ionut Constantinescu, Tiago Pimentel, Ryan Cotterell, and Alex Warstadt. 2025.
\newblock \href {https://doi.org/10.1162/tacl_a_00725} {Investigating critical
  period effects in language acquisition through neural language models}.
\newblock \emph{Transactions of the Association for Computational Linguistics},
  13:96--120.

\bibitem[{de~Varda and Marelli(2022)}]{de-varda-marelli-2022-effects}
Andrea de~Varda and Marco Marelli. 2022.
\newblock \href {https://doi.org/10.18653/v1/2022.findings-aacl.13} {The
  effects of surprisal across languages: Results from native and non-native
  reading}.
\newblock In \emph{Findings of the {A}ssociation for {C}omputational
  {L}inguistics: {AACL}-{IJCNLP} 2022}, pages 138--144, Online only.
  Association for Computational Linguistics.

\bibitem[{de~Varda and Marelli(2023)}]{de-varda-marelli-2023-scaling}
Andrea de~Varda and Marco Marelli. 2023.
\newblock \href {https://doi.org/10.18653/v1/2023.acl-short.14} {Scaling in
  cognitive modelling: a multilingual approach to human reading times}.
\newblock In \emph{Proceedings of the 61st Annual Meeting of the {A}ssociation
  for {C}omputational {L}inguistics (Volume 2: Short Papers)}, pages 139--149,
  Toronto, Canada. Association for Computational Linguistics.

\bibitem[{Diehl~Martinez et~al.(2025)Diehl~Martinez, Africa, Weiss, Salhan,
  Daniels, and Buttery}]{diehl-martinez-etal-2025-pico}
Richard Diehl~Martinez, David~Demitri Africa, Yuval Weiss, Suchir Salhan, Ryan
  Daniels, and Paula Buttery. 2025.
\newblock \href {https://doi.org/10.18653/v1/2025.emnlp-demos.22} {Pico: A
  modular framework for hypothesis-driven small language model research}.
\newblock In \emph{Proceedings of the 2025 Conference on Empirical Methods in
  Natural Language Processing: System Demonstrations}, pages 295--306, Suzhou,
  China. Association for Computational Linguistics.

\bibitem[{Duyck et~al.(2007)Duyck, Van~Assche, Drieghe, and
  Hartsuiker}]{duyck-etal-2007-visual}
Wouter Duyck, Eva Van~Assche, Denis Drieghe, and Robert~J. Hartsuiker. 2007.
\newblock \href {https://doi.org/10.1037/0278-7393.33.4.663} {Visual word
  recognition by bilinguals in a sentence context: {{Evidence}} for
  nonselective lexical access}.
\newblock \emph{Journal of Experimental Psychology: Learning, Memory, and
  Cognition}, 33(4):663--679.

\bibitem[{Ellis(2006)}]{ellis-2006-selective}
Nick~C. Ellis. 2006.
\newblock \href {https://doi.org/10.1093/applin/aml015} {Selective attention
  and transfer phenomena in l2 acquisition: {{Contingency}}, cue competition,
  salience, interference, overshadowing, blocking, and perceptual learning}.
\newblock \emph{Applied Linguistics}, 27(2):164--194.

\bibitem[{Foote(2011)}]{footeIntegratedKnowledgeAgreement2011}
Rebecca Foote. 2011.
\newblock \href {https://doi.org/10.1017/S0142716410000342} {Integrated
  knowledge of agreement in early and late english--{{Spanish}} bilinguals}.
\newblock \emph{Applied Psycholinguistics}, 32(1):187--220.

\bibitem[{Hollenstein and Beinborn(2021)}]{hollenstein-beinborn-2021-relative}
Nora Hollenstein and Lisa Beinborn. 2021.
\newblock \href {https://doi.org/10.18653/v1/2021.acl-short.19} {Relative
  importance in sentence processing}.
\newblock In \emph{Proceedings of the 59th Annual Meeting of the {A}ssociation
  for {C}omputational {L}inguistics and the 11th International Joint Conference
  on Natural Language Processing (Volume 2: Short Papers)}, pages 141--150,
  Online. Association for Computational Linguistics.

\bibitem[{Holm(1979)}]{Holm1979}
Sture Holm. 1979.
\newblock \href {http://www.jstor.org/stable/4615733} {A simple sequentially
  rejective multiple test procedure}.
\newblock \emph{Scandinavian Journal of Statistics}, 6(2):65--70.

\bibitem[{Jarvis and Pavlenko(2008)}]{jarvis-pavlenko-2008-crosslinguistic}
Scott Jarvis and Aneta Pavlenko. 2008.
\newblock \href {https://doi.org/10.4324/9780203935927} {\emph{Crosslinguistic
  Influence in Language and Cognition}}.
\newblock Routledge, New York.

\bibitem[{Jiang(2004)}]{jiangMorphologicalInsensitivitySecond2004}
Nan Jiang. 2004.
\newblock \href {https://doi.org/10.1017/S0142716404001298} {Morphological
  insensitivity in second language processing}.
\newblock \emph{Applied Psycholinguistics}, 25(4):603--634.

\bibitem[{Kallini et~al.(2025)Kallini, Jurafsky, Potts, and
  Bartelds}]{kallini-etal-2025-false}
Julie Kallini, Dan Jurafsky, Christopher Potts, and Martijn Bartelds. 2025.
\newblock \href {https://doi.org/10.18653/v1/2025.findings-emnlp.1153} {False
  {F}riends are not foes: Investigating vocabulary overlap in multilingual
  language models}.
\newblock In \emph{Findings of the {A}ssociation for {C}omputational
  {L}inguistics: {EMNLP} 2025}, pages 21138--21154, Suzhou, China. Association
  for Computational Linguistics.

\bibitem[{Kochmar et~al.(2026)Kochmar, Alhafni, Bann{\`o}, Bexte, Burstein,
  Horbach, Laarmann-Quante, Tack, Yaneva, and Yuan}]{bea-2026-1}
Ekaterina Kochmar, Bashar Alhafni, Stefano Bann{\`o}, Marie Bexte, Jill
  Burstein, Andrea Horbach, Ronja Laarmann-Quante, Anais Tack, Victoria Yaneva,
  and Zheng Yuan, editors. 2026.
\newblock \href {https://doi.org/10.18653/v1/2026.bea-1.0} {\emph{Proceedings
  of the 21st Workshop on Innovative Use of {NLP} for Building Educational
  Applications ({BEA} 2026)}}. Association for Computational Linguistics, San
  Diego, California, USA.

\bibitem[{Kuperman et~al.(2025)Kuperman, Schroeder, Acart{\"u}rk, Agrawal,
  Alexandre, Bolliger, Brasser, {Campos-Rojas}, Drieghe, {\DJ}ur{\dj}evi{\'c},
  de~Freitas, Goldina, Orellana, J{\"a}ger, J{\'o}hannesson, Khare, Kharlamov,
  Knudsen, Kristj{\'a}nsson, Lee, Lee, Leite, Mancini, Mihajlovi{\'c}, Mi{\v
  s}i{\'c}, Orekhova, Parshina, Stija{\v c}i{\'c}, Protopapas, Reich, Rimzhim,
  {Rothe-Neves}, S{\'a}, Covarrubias, Sekerina, Sigurdardottir, Smirnova,
  Srivastava, Teixeira, Ugrinic, Usal, Vakulya, Vieira, Verma, Wu, Xue,
  Zdravkovi{\'c}, Zhuo, Ziaka, and Siegelman}]{kuperman-etal-2025-new}
Victor Kuperman, Sascha Schroeder, Cengiz Acart{\"u}rk, Niket Agrawal,
  Dominick~M. Alexandre, Lena~S. Bolliger, Jan Brasser, C{\'e}sar
  {Campos-Rojas}, Denis Drieghe, Du{\v s}ica~Filipovi{\'c}
  {\DJ}ur{\dj}evi{\'c}, Luiz Vinicius~Gadelha de~Freitas, Sofya Goldina,
  Romualdo~Ib{\'a}{\~n}ez Orellana, Lena~A. J{\"a}ger, {\'O}mar~I.
  J{\'o}hannesson, Anurag Khare, Nik Kharlamov, Hanne B.~S. Knudsen, {\'A}rni
  Kristj{\'a}nsson, and 31 others. 2025.
\newblock \href {https://doi.org/10.1017/S0272263125000105} {New data on text
  reading in {{English}} as a second language: {{The Wave}} 2 expansion of the
  {{Multilingual Eye-Movement Corpus}} ({{MECO}})}.
\newblock \emph{Studies in Second Language Acquisition}, 47(2):677--695.

\bibitem[{Kuperman et~al.(2023)Kuperman, Siegelman, Schroeder, Acart{\"u}rk,
  Alexeeva, Amenta, Bertram, Bonandrini, Brysbaert, Chernova, Fonseca, Dirix,
  Duyck, Fella, Frost, Gattei, Kalaitzi, L{\~o}o, Marelli, Nisbet,
  Papadopoulos, Protopapas, Savo, Shalom, Slioussar, Stein, Sui, Taboh,
  T{\o}nnesen, and Usal}]{kuperman-etal-2023-text}
Victor Kuperman, Noam Siegelman, Sascha Schroeder, Cengiz Acart{\"u}rk,
  Svetlana Alexeeva, Simona Amenta, Raymond Bertram, Rolando Bonandrini, Marc
  Brysbaert, Daria Chernova, Sara Maria~Da Fonseca, Nicolas Dirix, Wouter
  Duyck, Argyro Fella, Ram Frost, Carolina~A. Gattei, Areti Kalaitzi, Kaidi
  L{\~o}o, Marco Marelli, and 11 others. 2023.
\newblock \href {https://doi.org/10.1017/S0272263121000954} {Text reading in
  {{English}} as a second language: {{Evidence}} from the {{Multilingual
  Eye-Movements Corpus}}}.
\newblock \emph{Studies in Second Language Acquisition}, 45(1):3--37.

\bibitem[{Lauro and Schwartz(2017)}]{LAURO2017217}
Justin Lauro and Ana~I. Schwartz. 2017.
\newblock \href {https://doi.org/10.1016/j.jml.2016.06.010} {Bilingual
  non-selective lexical access in sentence contexts: A meta-analytic review}.
\newblock \emph{Journal of Memory and Language}, 92:217--233.

\bibitem[{Lefever et~al.(2020)Lefever, Labat, and
  Singh}]{lefever-etal-2020-identifying}
Els Lefever, Sofie Labat, and Pranaydeep Singh. 2020.
\newblock \href {https://aclanthology.org/2020.lrec-1.504/} {Identifying
  cognates in {E}nglish-{D}utch and {F}rench-{D}utch by means of orthographic
  information and cross-lingual word embeddings}.
\newblock In \emph{Proceedings of the Twelfth Language Resources and Evaluation
  Conference}, pages 4096--4101, Marseille, France. European Language Resources
  Association.

\bibitem[{Levy(2008)}]{levyExpectationBasedSyntacticComprehension2008}
Roger Levy. 2008.
\newblock \href {https://doi.org/10.1016/j.cognition.2007.05.006}
  {Expectation-based syntactic comprehension}.
\newblock \emph{Cognition}, 106(3):1126--1177.

\bibitem[{Liang et~al.(2023)Liang, Gonen, Mao, Hou, Goyal, Ghazvininejad,
  Zettlemoyer, and Khabsa}]{liang-etal-2023-xlm}
Davis Liang, Hila Gonen, Yuning Mao, Rui Hou, Naman Goyal, Marjan
  Ghazvininejad, Luke Zettlemoyer, and Madian Khabsa. 2023.
\newblock \href {https://doi.org/10.18653/v1/2023.emnlp-main.813} {{XLM}-{V}:
  Overcoming the vocabulary bottleneck in multilingual masked language models}.
\newblock In \emph{Proceedings of the 2023 Conference on Empirical Methods in
  Natural Language Processing}, pages 13142--13152, Singapore. Association for
  Computational Linguistics.

\bibitem[{Luk and Shirai(2009)}]{luk-shirai-2009-acquisition}
Zoe Pei-sui Luk and Yasuhiro Shirai. 2009.
\newblock \href {https://doi.org/10.1111/j.1467-9922.2009.00524.x} {Is the
  acquisition order of grammatical morphemes impervious to {{L1}} knowledge?
  {{Evidence}} from the acquisition of plural -s, articles, and possessive 's}.
\newblock \emph{Language Learning}, 59(4):721--754.

\bibitem[{Marinis et~al.(2005)Marinis, Roberts, Felser, and
  Clahsen}]{marinisGapsSecondLanguage2005}
Theodore Marinis, Leah Roberts, Claudia Felser, and Harald Clahsen. 2005.
\newblock \href {https://doi.org/10.1017/S0272263105050035} {Gaps in second
  language sentence processing}.
\newblock \emph{Studies in Second Language Acquisition}, 27(1):53--78.

\bibitem[{Mayer~Martins et~al.(2026)Mayer~Martins, Huang, Herygers, and
  Beinborn}]{mayer-martins-etal-2026-boostedcats}
Jonas Mayer~Martins, Zhuojing Huang, Aaricia Herygers, and Lisa Beinborn. 2026.
\newblock \href {https://doi.org/10.18653/v1/2026.bea-1.74} {{B}oosted{C}ats at
  {BEA} 2026 shared task 1: What makes a word hard to learn? modeling {L}1
  influence on {E}nglish vocabulary difficulty}.
\newblock In \emph{Proceedings of the 21st Workshop on Innovative Use of {NLP}
  for Building Educational Applications ({BEA} 2026)}, pages 1047--1064, San
  Diego, California, USA. Association for Computational Linguistics.

\bibitem[{Moi and Patry(2025)}]{tokenizers}
Anthony Moi and Nicolas Patry. 2025.
\newblock Huggingface's tokenizers.
\newblock \url{https://github.com/huggingface/tokenizers}.
\newblock Version 0.21.4.

\bibitem[{Murakami and Alexopoulou(2016)}]{murakamiL1InfluenceAcquisition2016}
Akira Murakami and Theodora Alexopoulou. 2016.
\newblock \href {https://doi.org/10.1017/S0272263115000352} {L1 influence on
  the acquisition order of english grammatical morphemes: {{A}}learner corpus
  study}.
\newblock \emph{Studies in Second Language Acquisition}, 38(3):365--401.

\bibitem[{Oba et~al.(2023)Oba, Kuribayashi, Ouchi, and
  Watanabe}]{oba-etal-2023-second}
Miyu Oba, Tatsuki Kuribayashi, Hiroki Ouchi, and Taro Watanabe. 2023.
\newblock \href {https://doi.org/10.18653/v1/2023.findings-acl.856} {Second
  language acquisition of neural language models}.
\newblock In \emph{Findings of the {A}ssociation for {C}omputational
  {L}inguistics: {ACL} 2023}, pages 13557--13572, Toronto, Canada. Association
  for Computational Linguistics.

\bibitem[{Odlin(1989)}]{odlin-1989-language}
Terence Odlin. 1989.
\newblock \href {https://doi.org/10.1017/CBO9781139524537} {\emph{Language
  {{Transfer}}}}.
\newblock Cambridge {{Applied Linguistics}}. Cambridge University Press,
  Cambridge.

\bibitem[{Oh and Schuler(2023{\natexlab{a}})}]{oh-schuler-2023-transformer}
Byung-Doh Oh and William Schuler. 2023{\natexlab{a}}.
\newblock \href {https://doi.org/10.18653/v1/2023.findings-emnlp.128}
  {Transformer-based language model surprisal predicts human reading times best
  with about two billion training tokens}.
\newblock In \emph{Findings of the {A}ssociation for {C}omputational
  {L}inguistics: {EMNLP} 2023}, pages 1915--1921, Singapore. Association for
  Computational Linguistics.

\bibitem[{Oh and Schuler(2023{\natexlab{b}})}]{oh-schuler-2023-surprisal}
Byung-Doh Oh and William Schuler. 2023{\natexlab{b}}.
\newblock \href {https://doi.org/10.1162/tacl_a_00548} {Why does surprisal from
  larger transformer-based language models provide a poorer fit to human
  reading times?}
\newblock \emph{Transactions of the Association for Computational Linguistics},
  11:336--350.

\bibitem[{Oh et~al.(2024)Oh, Yue, and Schuler}]{oh-etal-2024-frequency}
Byung-Doh Oh, Shisen Yue, and William Schuler. 2024.
\newblock \href {https://doi.org/10.18653/v1/2024.eacl-long.162} {Frequency
  explains the inverse correlation of large language models' size, training
  data amount, and surprisal{'}s fit to reading times}.
\newblock In \emph{Proceedings of the 18th Conference of the {E}uropean Chapter
  of the {A}ssociation for {C}omputational {L}inguistics (Volume 1: Long
  Papers)}, pages 2644--2663, St. Julian{'}s, Malta. Association for
  Computational Linguistics.

\bibitem[{Papadimitriou and
  Jurafsky(2020)}]{papadimitriou-jurafsky-2020-learning}
Isabel Papadimitriou and Dan Jurafsky. 2020.
\newblock \href {https://doi.org/10.18653/v1/2020.emnlp-main.554} {{L}earning
  {M}usic {H}elps {Y}ou {R}ead: {U}sing transfer to study linguistic structure
  in language models}.
\newblock In \emph{Proceedings of the 2020 Conference on Empirical Methods in
  Natural Language Processing ({EMNLP})}, pages 6829--6839, Online. Association
  for Computational Linguistics.

\bibitem[{Patil et~al.(2022)Patil, Talukdar, and
  Sarawagi}]{patil-etal-2022-overlap}
Vaidehi Patil, Partha Talukdar, and Sunita Sarawagi. 2022.
\newblock \href {https://doi.org/10.18653/v1/2022.acl-long.18} {Overlap-based
  vocabulary generation improves cross-lingual transfer among related
  languages}.
\newblock In \emph{Proceedings of the 60th Annual Meeting of the {A}ssociation
  for {C}omputational {L}inguistics (Volume 1: Long Papers)}, pages 219--233,
  Dublin, Ireland. Association for Computational Linguistics.

\bibitem[{Pires et~al.(2019)Pires, Schlinger, and
  Garrette}]{pires-etal-2019-multilingual}
Telmo Pires, Eva Schlinger, and Dan Garrette. 2019.
\newblock \href {https://doi.org/10.18653/v1/P19-1493} {How multilingual is
  multilingual {BERT}?}
\newblock In \emph{Proceedings of the 57th Annual Meeting of the {A}ssociation
  for {C}omputational {L}inguistics}, pages 4996--5001, Florence, Italy.
  Association for Computational Linguistics.

\bibitem[{Rey and Neuh{\"a}user(2011)}]{Rey2011}
Denise Rey and Markus Neuh{\"a}user. 2011.
\newblock \href {https://doi.org/10.1007/978-3-642-04898-2_616}
  {\emph{Wilcoxon-Signed-Rank Test}}, pages 1658--1659.
\newblock Springer Berlin Heidelberg, Berlin, Heidelberg.

\bibitem[{Ringbom(2007)}]{ringbom-2007-crosslinguistic}
H{\aa}kan Ringbom. 2007.
\newblock \href {https://books.google.de/books?id=oeEM1tK1fy8C}
  {\emph{Cross-Linguistic Similarity in Foreign Language Learning}}.
\newblock Multilingual Matters.

\bibitem[{Ringbom and Jarvis(2009)}]{ringbom-jarvis-2009-importance}
H{\aa}kan Ringbom and Scott Jarvis. 2009.
\newblock \href {https://doi.org/10.1002/9781444315783.ch7} {The importance of
  cross-linguistic similarity in foreign language learning}.
\newblock In \emph{The {{Handbook}} of {{Language Teaching}}}, chapter~7, pages
  106--118. John Wiley \& Sons, Ltd.

\bibitem[{Salhan et~al.(2026)Salhan, Arnett, Michaelov, and
  Buttery}]{salhan-etal-2026-beetle}
Suchir Salhan, Catherine Arnett, James~A. Michaelov, and Paula Buttery. 2026.
\newblock \href {https://doi.org/10.18653/2026.emnlp-main.2276} {Beetle: A
  bilingual model suite for modelling second-language processing}.
\newblock In \emph{Proceedings of the 2026 Conference on Empirical Methods in
  Natural Language Processing}, pages 51754--51782, Budapest, Hungary.
  Association for Computational Linguistics.

\bibitem[{Skidmore et~al.(2025)Skidmore, Felice, and
  Dunn}]{skidmore-etal-2025-transformer}
Lucy Skidmore, Mariano Felice, and Karen Dunn. 2025.
\newblock \href {https://doi.org/10.18653/v1/2025.bea-1.12} {Transformer
  architectures for vocabulary test item difficulty prediction}.
\newblock In \emph{Proceedings of the 20th Workshop on Innovative Use of {NLP}
  for Building Educational Applications ({BEA} 2025)}, pages 160--174, Vienna,
  Austria. Association for Computational Linguistics.

\bibitem[{Smith and Levy(2013)}]{smithEffectWordPredictability2013}
Nathaniel~J. Smith and Roger Levy. 2013.
\newblock \href {https://doi.org/10.1016/j.cognition.2013.02.013} {The effect
  of word predictability on reading time is logarithmic}.
\newblock \emph{Cognition}, 128(3):302--319.

\bibitem[{Su et~al.(2024)Su, Ahmed, Lu, Pan, Bo, and Liu}]{SU2024127063}
Jianlin Su, Murtadha Ahmed, Yu~Lu, Shengfeng Pan, Wen Bo, and Yunfeng Liu.
  2024.
\newblock \href {https://doi.org/10.1016/j.neucom.2023.127063} {{{RoFormer}}:
  {{Enhanced}} transformer with rotary position embedding}.
\newblock \emph{Neurocomputing}, 568:127063.

\bibitem[{Tiffin-Richards(2024)}]{Tiffin-Richards_2024}
Simon~P. Tiffin-Richards. 2024.
\newblock \href {https://doi.org/10.1017/S1366728923000949} {Cognate
  facilitation in bilingual reading: The influence of orthographic and
  phonological similarity on lexical decisions and eye-movements}.
\newblock \emph{Bilingualism: Language and Cognition}, 27(5):964–981.

\bibitem[{Van~Assche et~al.(2011)Van~Assche, Drieghe, Duyck, Welvaert, and
  Hartsuiker}]{vanassche-etal-2011-influence}
Eva Van~Assche, Denis Drieghe, Wouter Duyck, Marijke Welvaert, and Robert~J.
  Hartsuiker. 2011.
\newblock \href {https://doi.org/10.1016/j.jml.2010.08.006} {The influence of
  semantic constraints on bilingual word recognition during sentence reading}.
\newblock \emph{Journal of Memory and Language}, 64(1):88--107.

\bibitem[{{van Hell} and Dijkstra(2002)}]{vanhellForeignLanguageKnowledge2002}
Janet~G. {van Hell} and Ton Dijkstra. 2002.
\newblock \href {https://doi.org/10.3758/BF03196335} {Foreign language
  knowledge can influence native language performance in exclusively native
  contexts}.
\newblock \emph{Psychonomic Bulletin \& Review}, 9(4):780--789.

\bibitem[{Warstadt et~al.(2020)Warstadt, Parrish, Liu, Mohananey, Peng, Wang,
  and Bowman}]{warstadt-etal-2020-blimp-benchmark}
Alex Warstadt, Alicia Parrish, Haokun Liu, Anhad Mohananey, Wei Peng, Sheng-Fu
  Wang, and Samuel~R. Bowman. 2020.
\newblock \href {https://doi.org/10.1162/tacl_a_00321} {{BL}i{MP}: The
  benchmark of linguistic minimal pairs for {E}nglish}.
\newblock \emph{Transactions of the Association for Computational Linguistics},
  8:377--392.

\bibitem[{Wilcox et~al.(2023)Wilcox, Pimentel, Meister, Cotterell, and
  Levy}]{wilcox-etal-2023-testing}
Ethan~G. Wilcox, Tiago Pimentel, Clara Meister, Ryan Cotterell, and Roger~P.
  Levy. 2023.
\newblock \href {https://doi.org/10.1162/tacl_a_00612} {Testing the predictions
  of surprisal theory in 11 languages}.
\newblock \emph{Transactions of the Association for Computational Linguistics},
  11:1451--1470.

\bibitem[{Wu and Dredze(2019)}]{wu-dredze-2019-beto}
Shijie Wu and Mark Dredze. 2019.
\newblock \href {https://doi.org/10.18653/v1/D19-1077} {Beto, bentz, becas: The
  surprising cross-lingual effectiveness of {BERT}}.
\newblock In \emph{Proceedings of the 2019 Conference on Empirical Methods in
  Natural Language Processing and the 9th International Joint Conference on
  Natural Language Processing ({EMNLP}-{IJCNLP})}, pages 833--844, Hong Kong,
  China. Association for Computational Linguistics.

\bibitem[{Yadavalli et~al.(2023)Yadavalli, Yadavalli, and
  Tobin}]{yadavalli-etal-2023-slabert}
Aditya Yadavalli, Alekhya Yadavalli, and Vera Tobin. 2023.
\newblock \href {https://doi.org/10.18653/v1/2023.acl-long.657} {{SLABERT} talk
  pretty one day: Modeling second language acquisition with {BERT}}.
\newblock In \emph{Proceedings of the 61st Annual Meeting of the {A}ssociation
  for {C}omputational {L}inguistics (Volume 1: Long Papers)}, pages
  11763--11777, Toronto, Canada. Association for Computational Linguistics.

\bibitem[{Škrjanec et~al.(2026)Škrjanec, Winther, Demberg, and
  Frank}]{krjanec-etal-2026-is}
Iza Škrjanec, Irene~Elisabeth Winther, Vera Demberg, and Stefan~L. Frank.
  2026.
\newblock \href {https://doi.org/10.63317/29mhg9umxszj} {Is cross-lingual
  transfer in bilingual models human-like? a study with overlapping word forms
  in dutch and english}.
\newblock In \emph{Proceedings of the 15th Workshop on Cognitive Modeling and
  Computational Linguistics}, pages 110--123, Palma, Mallorca, Spain. European
  Language Resources Association (ELRA).

\end{thebibliography}
\newpage

\appendix
\section{Training Hyperparameters}
\label{app:hyperpara}

\Cref{tab:architecture,tab:l2_hyperparams,tab:embedft_hyperparams} summarize the main training hyperparameters used for GPT-2-small and Pico-medium during L1 and L2 training phases. 

\begin{table*}[htbp]
\centering
\small
\begin{tabular}{lll}
\toprule
\textbf{Hyperparameter} & \textbf{Pico-medium} & \textbf{GPT-2 small} \\
\midrule
\multicolumn{3}{l}{\textit{Model architecture}} \\
Hidden size & 768 & 768 \\
Number of layers & 12 & 12 \\
Number of attention heads & 12 & 12 \\
FFN dimension & 3072 & 3072 \\
Positional encoding & Rotary Position Embedding & Absolute Position Embeddings \\
Dropout & 0.01 & 0.1 \\
\midrule
\multicolumn{3}{l}{\textit{L1 pretraining}} \\
Training data & CC100 L1 corpus & CC100 L1 corpus \\
Tokens & 4B tokens & 4B tokens \\
Vocabulary & 20k L1 BPE & 20k L1 BPE \\
Sequence length & 1024 & 256 \\
Batch size & 64 & 64 \\
Gradient accumulation & 4 & 1 \\
Learning rate & $3\times10^{-4}$ & $5\times10^{-4}$ \\
Warmup steps & 1,000 & 30 \\
Weight decay & 0.01 & 0.1 \\
\bottomrule
\end{tabular}
\caption{Model architecture and L1 pretraining hyperparameters for Pico-medium and GPT-2 small.}
\label{tab:architecture}
\end{table*}

\begin{table}[htbp]
\centering
\small
\begin{tabular}{lrr}
\toprule
\textbf{Hyperparameter} & \textbf{Pico} & \textbf{GPT-2} \\
\midrule
Data & L1 replay + EN & L1 replay + EN \\
EN tokens & $\sim$2B & $\sim$2B \\
Seq. length & 1024 & 256 \\
Batch size & 64 & 64 \\
Grad. accum. & 4 & 16 \\
Tokens/update & 262K & 262K \\
Learning rate & $3\times10^{-4}$ & $3\times10^{-4}$ \\
Warmup & 1000 & 1000 \\
Weight decay & 0.01 & 0.1 \\
Trainable & All & All \\
\bottomrule
\end{tabular}
\caption{Hyperparameters for full L2 learning with L1 replay. The same settings are used for all vocabulary conditions.}
\label{tab:l2_hyperparams}
\end{table}

\begin{table}[htbp]
\centering
\small
\begin{tabular}{lr}
\toprule
\textbf{Hyperparameter} & \textbf{GPT-2} \\
\midrule
Training data & English only \\
English tokens & $\sim$2B \\
Sequence length & 256 \\
Batch size & 64 \\
Gradient accumulation & 1 \\
Tokens/update & 16,384 \\
Learning rate & $5\times10^{-4}$ \\
Warmup steps & 30 \\
Weight decay & 0.1 \\
Trainable parameters & Embeddings + LM head \\
\bottomrule
\end{tabular}
\caption{Hyperparameters for the frozen transformer block setting. All transformer layers are frozen, and only lexical parameters (token embeddings, positional embeddings, and language modeling head) are updated.}
\label{tab:embedft_hyperparams}
\end{table}

\paragraph{Computational Resources}
All experiments were conducted on a single NVIDIA A100 80GB GPU. The average wall-clock training time was approximately 32 hours for L1 pretraining. During the L2 training phase, full adaptation with L1 replay required approximately 44 hours on average, while lexical swap required approximately 19 hours with the same token budget.

\section{Licenses and Data Usage}
\label{app:licenses}
This work uses publicly available models, datasets, and linguistic resources, subject to their respective licenses. The licensing information for the resources used in this work is summarized below.
\paragraph{Language models:} GPT-2 is released under the MIT License, and Pico is released under the Apache License 2.0. 
\paragraph{Eye-tracking datasets:} The MECO data used in this work are released under the CC BY-NC-ND 4.0 license. CELER is released under the CC BY 4.0 license.
\paragraph{Cognate resources:} For German and Spanish, we derive English--German and English--Spanish cognate pairs from the curated resources provided by \citet{skidmore-etal-2025-transformer}. This dataset is part of \citet{bea-2026-1} and is released under the CC BY-NC 4.0 license.

\section{Vocabulary Overlap}
\label{app:vocab_stat}

The vocabulary conditions vary in how they account for lexical overlap. The ratio of shared tokens depends on the lexical proximity of the two languages and the distributional characteristics of the tokenizer training data. Table~\ref{tab:composition} provides a detailed overview for the \textsc{Modular} and \textsc{Adaptive} conditions. Percentages are relative to the size of the merged vocabulary (\textsc{Modular}) and the size of the bilingual vocabulary held constant at 30k (\textsc{Adaptive}). It can be seen that the ratio of shared tokens for the \textsc{Modular} condition ranges from 2.3\% to 15.4\%. For the \textsc{Adaptive} condition, 58.7\% to 66.2\% of the bilingual vocabulary can be reused from the L1 phase. 

\begin{table*}[htbp]
\centering
\small
\setlength{\tabcolsep}{4pt}
\begin{tabular}{lrrrrrrr}
\toprule
& \multicolumn{4}{c}{\textbf{\textsc{Modular}}} & \multicolumn{3}{c}{\textbf{\textsc{Adaptive}}} \\
\cmidrule(lr){2-5}\cmidrule(lr){6-8}
\textbf{L1} & Vocab Size & Shared & L2-only & \% shared & L1 & \% L1 reuse & L2 approx.  \\
\midrule
German     & 26{,}981 & 3{,}019 & 6{,}981 & 11.2\% & 18{,}479 & 61.6\% & 9{,}038 \\
Dutch      & 25{,}995 & 4{,}005 & 5{,}995 & 15.4\% & 18{,}498 & 61.7\% & 9{,}271 \\
Spanish    & 27{,}085 & 2{,}915 & 7{,}085 & 10.8\% & 17{,}612  & 58.7\% & 8{,}949\\
Portuguese & 26{,}595 & 3{,}405 & 6{,}595 & 12.8\% & 18{,}088  & 60.3\% & 9{,}011\\
Arabic     & 28{,}945 & 1{,}055 & 8{,}945 &  3.6\% & 19{,}863  & 66.2\% & 9{,}484\\
Chinese    & 29{,}320 &   680 & 9{,}320 &  2.3\% & 19{,}784  & 65.9\% & 8{,}894\\
Japanese   & 29{,}283 &   717 & 9{,}283 &  2.4\% & 19{,}082  & 63.6\% & 9{,}135\\
\bottomrule
\end{tabular}
\caption{For the \textsc{Modular} condition, the vocabulary size is determined by the amount of shared lexical entries between $V_{L1}$ and $V_{L2}$. Out of the 10,000 entries in $V_{L2}$, all non-shared L2-only entries are added to the 20,000 entries of $V_{L1}$. For the \textsc{Adaptive} condition, the vocabulary size of $V_{bilingual}$ is always fixed to 30,000 lexical entries. The ratio of entries that already occurred in the vocabulary of the monolingual L1 tokenizer (consisting of 20,000 entries) is provided in the column "L1 reuse". The number of entries that overlap with the vocabulary of the L2-only tokenizer (consisting of 10,000 entries) is provided in the column "L2 approx.", serving as an estimate of L2 tokens in the $V_{bilingual}$.} 
\label{tab:composition}
\end{table*}

\subsection{English Fertility}
We calculate the fertility that the bilingual tokenizer and the L2-only tokenizer obtain for the English texts in CELER and MECO as the ratio of subword tokens over words. For comparison, we provide the value for the pre-trained GPT-2 tokenizer, which uses a vocabulary of 50{,}257 lexical entries. Fertility is lower for the $T_{bilingual}$ tokenizer than for $T_{L2}$ as shown in \Cref{tab:fertility}, consistent with its larger vocabulary (30k vs 10k).

\begin{table*}[htbp]
\centering
\small
\setlength{\tabcolsep}{4pt}
\begin{tabular}{lrrrrrr}
\toprule
& \multicolumn{3}{c}{\textbf{CELER}} & \multicolumn{3}{c}{\textbf{MECO}} \\
\cmidrule(lr){2-4}\cmidrule(lr){5-7}
\textbf{L1} & $T_{bilingual}$ & $T_{L2}$ & GPT-2 & $T_{bilingual}$ & $T_{L2}$ & GPT-2\\
\textbf{Size} & $30k$ & $10k$ & $50k$ & $30k$ & $10k$ & $50k$  \\
\midrule
German     & 1.34 & 1.40 & 1.29 & 1.26 & 1.30 & 1.17 \\
Dutch      & 1.30 & 1.40 & 1.29 & 1.23 & 1.30 & 1.17 \\
Spanish    & 1.32 & 1.40 & 1.29 & 1.23 & 1.30 & 1.17 \\
Portuguese & 1.33 & 1.40 & 1.29 & 1.24 & 1.30 & 1.17 \\
Arabic     & 1.39 & 1.40 & 1.29 & 1.30 & 1.30 & 1.17 \\
Chinese    & 1.39 & 1.40 & 1.29 & 1.29 & 1.30 & 1.17 \\
Japanese   & 1.34 & 1.40 & 1.29 & 1.25 & 1.30 & 1.17 \\
\bottomrule
\end{tabular}
\caption{Mean subword pieces per English word. $T_{bilingual}$ 30k is the \textsc{Static}/\textsc{Adaptive} tokenizer for each L1; $T_{L2}$ 10k is the \textsc{Modular} tokenizer; GPT-2 is the native GPT-2 BPE.}
\label{tab:fertility}
\end{table*}

\section{Eye-tracking Dataset Statistics}
\label{app:et_statistics}

We use two English-as-L2 eye-tracking datasets, MECO and CELER, for evaluating
the alignment between model surprisal and human reading behavior. \Cref{tab:et_datasets} shows which dataset includes which languages. \Cref{tab:meco_stats}  and \Cref{tab:celer_stats} summarize the participants, observations, and filtering procedures used in the analyses.

\begin{table}[htbp]
\centering
\small
\begin{tabular}{lll}
\toprule
\textbf{Languages} &
\textbf{MECO} &
\textbf{CELER} \\
\midrule
German            & \phantom{aa}\cmark & \phantom{aa}\xmark \\
Dutch              & \phantom{aa}\cmark & \phantom{aa}\xmark \\
Spanish          & \phantom{aa}\cmark & \phantom{aa}\cmark \\
Portuguese         & \phantom{aa}\cmark & \phantom{aa}\cmark \\
Arabic     & \phantom{aa}\xmark & \phantom{aa}\cmark \\
Japanese     & \phantom{aa}\xmark & \phantom{aa}\cmark \\
Chinese     & \phantom{aa}\cmark & \phantom{aa}\cmark \\
\bottomrule

\end{tabular}
\caption{L1 coverage of eye-tracking datasets}
\label{tab:et_datasets}
\end{table}

\subsection{MECO}

For MECO, we include Chinese, Dutch, German, Portuguese, and Spanish L2
readers. We remove observations with invalid dwell times. 

\begin{table}[htbp]
\centering
\small
\begin{tabular}{lrrr}
\toprule
L1 & Participants & Words & Passages \\
\midrule
Chinese & 89 & 97,022 & 12 \\
Dutch & 47 & 35,820 & 12 \\
German & 90 & 114,870 & 12 \\
Portuguese & 54 & 68,258 & 12 \\
Spanish & 45 & 57,864 & 12 \\
\midrule
Total & 325 & 373,834 & 12 \\
\bottomrule
\end{tabular}
\caption{MECO statistics after filtering.}
\label{tab:meco_stats}
\end{table}

The MECO stimuli consist of 12 English Wikipedia-style passages
(approximately 1,658 words each). Although sentence segmentation produces 91
linguistic sentences, the main reading-time regression treats each passage as
the analysis unit. Surprisal alignment removes only a small fraction of
observations (e.g., 114,309 of 114,870 German observations are retained for the
bilingual model).

\subsection{CELER}
We include L2 readers with Arabic, Chinese, Japanese, Portuguese, and Spanish
as their L1. English L1 participants are excluded. We restrict the analysis to
the 71 shared sentence IDs used across experiments and remove observations with
invalid dwell times, word frequency, or word length. To reduce variability due
to proficiency differences, we apply a within-L1 MichiganLG percentile filter,
retaining participants between the 25th and 75th percentile. 

\begin{table}[htbp]
\centering
\small
\begin{tabular}{lrrr}
\toprule
L1 & Participants & Words & Sent. \\
\midrule
Arabic & 12 & 6,873  & 71 \\
Chinese & 37 & 20,307  & 71 \\
Japanese & 37 & 22,294  & 71 \\
Portuguese & 31 & 17,670  & 71 \\
Spanish & 36 & 20,427 & 71 \\
\midrule
Total & 153 & 87,571  & 71 \\
\bottomrule
\end{tabular}
\caption{CELER statistics after filtering. Word counts before and after surprisal
alignment are reported separately.}
\label{tab:celer_stats}
\end{table}

Without the proficiency filter, CELER contains 296 L2 participants and 169,112
word observations over the same 71 sentences. The MichiganLG percentile filter
is computed separately within each L1 group.

\subsection{Cognate Analysis Subset}
For the cognate analysis, we use only MECO participants with available English--L1 cognate annotations. The final subset contains 182 participants (German: 90, Spanish: 45, Dutch: 47) and 208,554 word observations.

\section{Construction of the English--German and English--Spanish Cognate Lexica}
\label{app:cognate-preprocessing}

To construct English--German and English--Spanish cognate lexica, we start from the bilingual translation resources released by \citet{skidmore-etal-2025-transformer}. We pool all \texttt{L1\_word}--\texttt{en\_word} pairs across all the data splits for each language. We then normalize the source-language entries by removing annotation artifacts in the glosses. When multiple source-language alternatives are listed for the same English target, we retain the alternative with the highest orthographic similarity to the English form.

Orthographic similarity is computed as normalized Levenshtein similarity,
\[
\mathrm{sim}(x,y)=1-\frac{d_{\mathrm{Lev}}(x,y)}{\max(|x|,|y|)},
\]
where $d_{\mathrm{Lev}}$ is the Levenshtein edit distance between the lowercased written forms. Multiword expressions are preserved as they appear in the source lexicon. Candidate pairs are ranked by this similarity score, and only pairs with similarity of at least 0.5 are retained as cognates. To identify the relevant part-of-speech categories, we use spaCy 3.8.14 with the English model \texttt{en\_core\_web\_sm} 3.8.0. We apply spaCy's Universal Dependencies POS tags (\texttt{token.pos\_}) and include only nouns and adjectives in our analysis, retaining cognate types with at least one MECO occurrence tagged as \textsc{NOUN}, \textsc{PROPN}, or \textsc{ADJ}. This procedure yields the final English--German and English--Spanish cognate lexica used in our analyses. We acknowledge that this process might introduce more noise compared to the carefully curated English--Dutch cognate pairs \citep{lefever-etal-2020-identifying}.

\section{Cognate Statistics}
\label{app:cognate-stats}

\begin{table}[htbp]
\centering
\small
\label{tab:cognate_combined}
\begin{tabular}{lrrr}
\toprule
 & \texttt{DE} & \texttt{NL} & \texttt{ES} \\
\midrule
\multicolumn{4}{l}{\textit{Stimulus inventory}} \\
\quad Types in MECO        & 88    & 177   & 57 \\
\quad Noun/Adj. types             & 70    & 132   & 46 \\
\midrule
\multicolumn{4}{l}{\textit{Reading-time observations}} \\
\quad Cognate fixations                & 9{,}553   & 5{,}552 & 3{,}040 \\
\quad Non-cognate fixations            & 104{,}756 & 30{,}086 & 54{,}510 \\
\quad Cognate share (\%)               & 8.4   & 15.6  & 5.3 \\
\bottomrule
\end{tabular}
\caption{Cognate stimuli and reading-time data by L1. Stimulus rows count cognate-lexicon types attested in the MECO texts, before and after restricting to nouns and adjectives. The MECO texts contain approximately 691 types and 1{,}658 tokens. Reading-time rows report fixations on noun and adjective stimuli. Cognate share is the proportion of fixations on cognate stimuli out of all fixations.}
\end{table}

\section{Additional results}
\label{app:add_results}
This section presents supporting results for performance on linguistic benchmarks and evaluation on model processing profiles.

\begin{figure*}[ht]
    \centering
    \includegraphics[width=0.92 \linewidth]{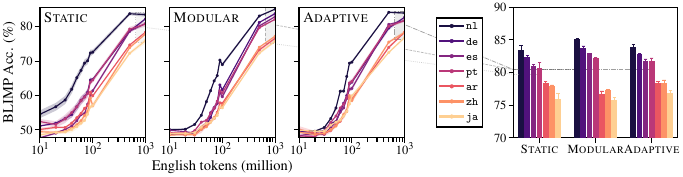}
    \caption{Morphological accuracy on English BLiMP tasks for an L2 GPT-2 model trained on the full adaptation regime that includes L1 replay. \textbf{Left:} mean $\pm$ SEM learning trajectories over English tokens for the three conditions \textsc{Static}, \textsc{Modular}, and \textsc{Adaptive}. Curves are seed-averaged, and shading indicates SEM. \textbf{Right:} Results for the checkpoint that has seen 1B English tokens.}
    \label{fig:morph_gpt2}
\end{figure*}

\begin{figure*}[ht]
    \centering
    \includegraphics[width=0.92 \linewidth]{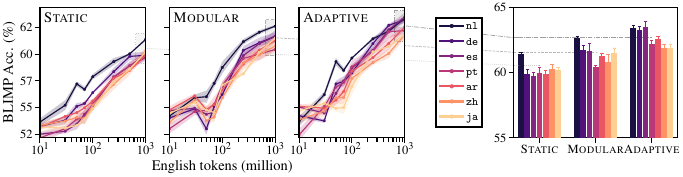}
    \caption{Overall accuracy on English BLiMP tasks for an L2 Pico model trained on the full adaptation regime that includes L1 replay. \textbf{Left:} mean $\pm$ SEM learning trajectories over English tokens for the three conditions \textsc{Static}, \textsc{Modular}, and \textsc{Adaptive}. Curves are seed-averaged, and shading indicates SEM. \textbf{Right:} Results for the checkpoint that has seen 1B English tokens.}
    \label{fig:overall_pico}
\end{figure*}

\begin{figure*}[ht]
    \centering
    \includegraphics[width=0.92 \linewidth]{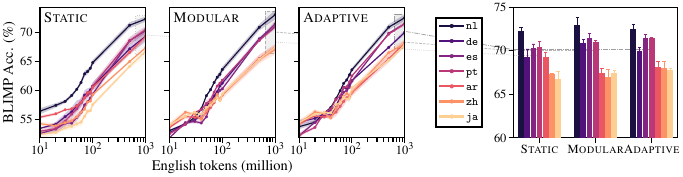}
    \caption{Overall accuracy on English BLiMP tasks for an L2 GPT-2 model trained on the full adaptation regime that includes L1 replay. \textbf{Left:} mean $\pm$ SEM learning trajectories over English tokens for the three conditions \textsc{Static}, \textsc{Modular}, and \textsc{Adaptive}. Curves are seed-averaged, and shading indicates SEM. \textbf{Right:} Results for the checkpoint that has seen 1B English tokens.}
    \label{fig:overall_gpt2}
\end{figure*}

\Cref{fig:morph_gpt2} shows the averaged accuracy on the morphology-focused tasks of English BLiMP for an L2 GPT-2 model trained on the full adaptation regime. Similar to its Pico counterpart, GPT-2 shows different learning curves when we use different vocabulary setups. In \textsc{Static}, we see the highest performance for Dutch with a relatively big margin already with 10M English training data. However, results from the other languages do not show clear typologically related clustering before seeing 100M English tokens, which echoes the results from Pico. In \textsc{Modular} and \textsc{Adaptive}, the language grouping emerges over time already before the 100M checkpoint, and this grouping persists until the 1B checkpoint. Unlike the results from Pico, however, we do not see a big difference between different vocabulary setups at the 1B checkpoint.

\Cref{fig:overall_pico,fig:overall_gpt2} show the overall accuracy on all 67 English BLiMP tasks from both Pico and GPT-2, respectively. The pattern of the learning curves and the results at the 1B English checkpoint largely overlap with what we have seen in \Cref{fig:blimp-trajectory,fig:morph_gpt2}.

\begin{figure*}[ht]
    \centering
    \includegraphics[width=0.92 \linewidth]{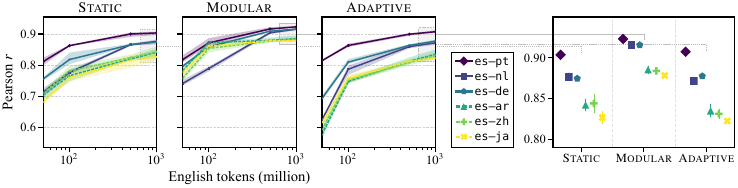}
    \caption{Similarity of L2 surprisal profiles expressed as Pearson's correlation over word-level surprisal for pairs of L1s; values are taken from GPT-2. For readability, we only plot all possible pairs involving Spanish, but tendencies for other language pairs are comparable. We examine coarse trajectories over L2 learning data to confirm the main results(left) and zoom in on the final checkpoint with 1B English exposure (right).}
    \label{fig:surprisal_gpt2}
\end{figure*}
\begin{figure*}[ht]
    \centering
    \includegraphics[width=0.92 \linewidth]{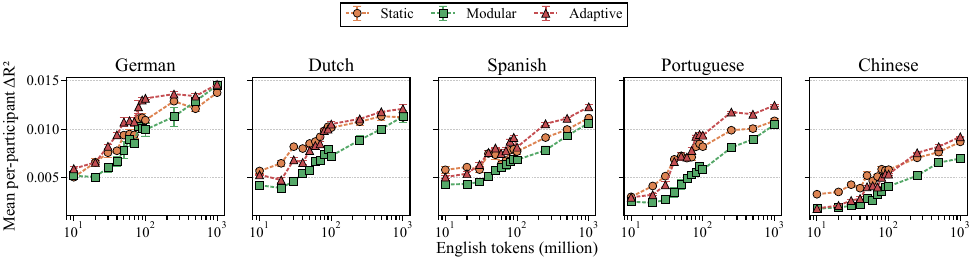}
    \caption{Per-L1 trajectory of Pico surprisal alignment with MECO reading times. Each panel shows mean per-participant $\Delta$ R² (surprisal over frequency, length, and position controls) for German, Dutch, Spanish, Portuguese, and Chinese L2 readers as a function of English tokens seen. Curves are mean ± SEM across three training seeds for \textsc{Static}, \textsc{Modular}, and \textsc{Adaptive}.}
    \label{fig:delta_r2_checkpoints_l1}
\end{figure*}

We see similar results in \Cref{fig:surprisal_gpt2} as in \Cref{fig:surprisal}. Again, we see that Pearson's correlation of surprisal profiles gradually increases with growing L2 exposure. When examining the differences between the vocabulary conditions, we see that models trained with the \textsc{Adaptive} or \textsc{Static} vocabulary show stronger differences in surprisal profiles across languages and that similarities are ordered by typological proximity of the language pair. However, unlike in \Cref{fig:surprisal}, where the results show models trained with the \textsc{Modular} condition have no clear pattern of typological sensitivity, GPT-2 models trained with \textsc{Modular} do show a similar but weaker pattern to that of their \textsc{Adaptive} or \textsc{Static} counterparts. 

\begin{figure}[ht]
    \centering
    \includegraphics[width=0.92 \linewidth]{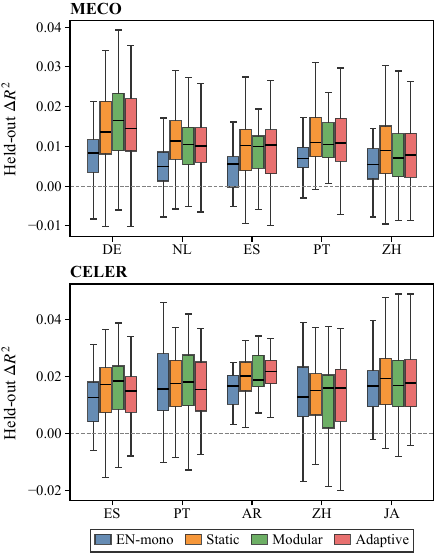}
    \caption{Per-participant incremental $R^2$ ($\Delta R^2$) obtained by adding language-model surprisal to a linear model predicting log reading times from log word frequency, word length, and word position. Surprisal is extracted from the English-only baseline (\textsc{EN-mono}) and the three bilingual vocabulary conditions (\textsc{Static}, \textsc{Modular}, and \textsc{Adaptive}) after they have seen $\sim$ 1 billion English words. Top: MECO. Bottom: CELER. Boxes show the distribution of participant-level $\Delta R^2$; the dashed line indicates no improvement over the baseline without surprisal.}
    \label{fig:delta_r2_gpt2}
\end{figure}

\Cref{fig:delta_r2_gpt2} shows per-participant incremental $R^2$ ($\Delta R^2$) obtained by adding language-model surprisal from GPT-2 models to a linear model predicting log reading times from log word frequency, word length, and word position. On average, L1-informed models show a better fit to English reading times of L2 learners. However, the model fit gained from different vocabulary setups shows a more mixed picture compared to  \Cref{fig:delta_r2}. Here, \textsc{Adaptive} and \textsc{Static} are usually on par with each other in MECO, and do not show a clear pattern. As we discussed in \Cref{sec:rt_fit}, eye tracking data usually show a wide variety of individual differences; thus, it is hard to disentangle different effects. Future work will focus on disentangling cross-lingual transfer, vocabulary overlap, and individual differences.

\section{AI Usage Disclosure}
AI assistants were used in this work for assistance beyond basic proofreading. Specifically, AI tools were used to support the visualization of experimental results. All code and outputs produced with AI assistance were manually reviewed and verified by the authors. 

\end{document}